\documentclass[a4paper,twoside]{article}

\usepackage{epsfig}
\usepackage{subcaption}
\usepackage{calc}
\usepackage{amssymb}
\usepackage{amstext}
\usepackage{amsmath}
\usepackage{amsthm}
\usepackage{multicol}
\usepackage{pslatex}
\usepackage{apalike}
\usepackage{algorithm2e}
\usepackage[bottom]{footmisc}
\usepackage{SCITEPRESS}     % Please add other packages that you may need BEFORE the SCITEPRESS.sty package.
\usepackage{booktabs}
\usepackage{multirow}
\usepackage[hidelinks]{hyperref}

\begin{document}

\title{CAPRE: Counterfactual-Augmented Path-Based Reasoning for Extrapolative Link Prediction on Temporal Knowledge Graphs}

\author{\authorname{Dang Huynh\sup{1,2}\orcidAuthor{0000-0001-9487-7281}, Minh Khau\sup{1,2}\orcidAuthor{0009-0009-6426-2652}, Thanh Le\sup{1,2}\orcidAuthor{0000-0002-2180-4222}, and Bac Le\sup{1,2}\orcidAuthor{0000-0002-4306-6945}}
  \affiliation{\sup{1}Faculty of Information Technology, University of Science, Ho Chi Minh City, Vietnam}
  \affiliation{\sup{2}Vietnam National University, Ho Chi Minh City, Vietnam}
  \email{
    hlhdang@fit.hcmus.edu.vn,
    23C15032@student.hcmus.edu.vn,
    lnthanh@fit.hcmus.edu.vn,
    lhbac@fit.hcmus.edu.vn
  }
}
% \author{Anonymous Authors}


\abstract{
  Temporal knowledge graphs have tremendous potential for applications, yet the approaches taken to perform link prediction on them continue to suffer from either degrading performance at distant timesteps for history-based interaction forecasting methods or ineffectiveness against over-squashed neighbors for reinforcement learning-based path reasoning algorithms, let alone the temporal embeddings, which are incapable of extrapolation beyond training timestamps. As an effort to tackle the extrapolative link prediction with generalization capability and efficient neighborhood handling, we present CAPRE, or Counterfactual-Augmented Path-based Reasoning for Extrapolation, a methodological framework built upon path-based reasoning to ensure extrapolative prediction while also sampling negative counterfactuals to help the scoring network distinguish paths of true positives against highly similar negatives. The proposed method also demonstrates generalizability with increasing performance at future timestamps, beyond the training's temporal cutoff, in stark contrast with most of the advanced extrapolation models.
  % An extensive benchmark on established datasets such as GDELT and ICEWS families illustrates CAPRE's significant improvements over previous state-of-the-art proposals where large gaps of over 10\% are observed for discriminative metrics such as Mean Reciprocal Rank and Hits@1 while a more conservative gain of 8\% is attained on recalling metric Hits@3. Furthermore, temporal evaluations also confirm high extrapolation capability that is aligned with the framework's design goals and paves a way to improve this generalization through replacing its components with more advanced algorithms.
  Extensive benchmarks on GDELT and ICEWS reveal CAPRE surpasses state-of-the-art methods by over 10\% in MRR and Hits@1 and 8\% in Hits@3. Temporal evaluations further confirm high extrapolation capability, aligning with design goals and enabling future improvements.
}

\onecolumn \maketitle \normalsize \setcounter{footnote}{0} \vfill

% Main content
% \input{content/introduction}
\vspace{-1em}
\section{\uppercase{Introduction}}
\label{sec:intro}
\vspace{-1em}

Knowledge graphs represent entities and relations as typed, multi-relational structures, supporting reasoning beyond surface co-occurrence \cite{hogan2021knowledge}. Temporal knowledge graphs (TKGs) attach timestamps to facts, enabling temporal link prediction to extrapolate future events from history. This underpins forecasting in datasets like ICEWS \cite{icews} and GDELT \cite{gdelt}, aiding resource prioritization and risk detection.
Prior TKG work adapts static embeddings \cite{leblay2018ttranse,garciaduran2018tadistmult}, requiring predefined candidates that hinder open-world use. Path-based methods like MINERVA~\cite{das2018minerva} offer candidate-free reasoning but underutilize temporal signals. We revisit temporal path reasoning on ICEWS and GDELT, framing stepwise endpoint selection as a sequential decision problem via Transformer context~\cite{vaswani2017attention}. Unlike history-only models \cite{jin2020renet,li2021regcn} that degrade beyond training horizons, our approach treats interactions as traversable structure. CAPRE addresses over-squashing~\cite{alon2020oversquashing} with counterfactual negative sampling~\cite{wachter2018counterfactual} in embedding space, sharpening discrimination without candidate lists.

In this work, we make three novel contributions including:
(i) A methodological framework of temporal link prediction, named CAPRE, which casts multi-hop path reasoning as sequence scoring, enabling direct use of sequential modeling architecture over the tokenized paths;
(ii) A counterfactual sampling mechanism that draws hard negatives from local neighborhoods in embedding space to train a path scorer to be discriminative on fine-grained structural details;
(iii) Strong empirical gains on standard benchmarks
% (ICEWS14, ICEWS05-15, ICEWS18, and GDELT)
against state-of-the-art methods, with significant improvements on discriminative metrics such as MRR with +10\% and Hits@$1$ with +15\% on average, as well as the recalling metric of Hits@$3$ with average +8\% gap.

% The remainder of this paper is organized as follows. Section~\ref{sec:background} presents TKG preliminaries, task definitions, and evaluation protocols. Section~\ref{sec:related} reviews the literature across embedding based, logic and path oriented, and history based approaches and highlights the gaps that our algorithm addresses. Section~\ref{sec:method} details our proposed method, CAPRE, including the algorithm for path exploration, the counterfactual sampling rule, and the discriminative path scoring network. Section~\ref{sec:exp} reports experimental settings and results, ablations, and analyses on established benchmarks. Section~\ref{sec:conc} concludes with limitations and directions for future work.

% \input{content/background}
% \input{content/background-icaart}
% \input{content/related-work}
\vspace{-1em}
\section{\uppercase{Related Work}}
\label{sec:related}
\vspace{-1em}
Knowledge graph reasoning methods can be broadly categorized into embedding-based models, symbolic and path-based reasoning, and history-based approaches. Knowledge graph embeddings (KGE) transform symbolic elements of the graph into low-dimensional continuous vectors, learning a scoring function $f$ to assess the plausibility of triplets based on these embeddings. Translation-based methods \cite{transe,sun2019rotate} model relations as vector translations or rotations, with temporal variants such as \cite{leblay2018ttranse,dasgupta2018hyte} incorporating time projections; meanwhile, multiplicative models \cite{yang2015dismult,trouillon2016complex} leverage tensor products to capture interactions, and TComplEx \cite{lacroix2020tcomplex} extends this capability to temporal periodicity. Complementing these, deep learning approaches \cite{jin2020renet,zhu2021cygnet} employ recurrent encoders to process temporal sequences.

Symbolic reasoning builds on these embeddings through logical methods that mine interpretable rules using inductive logic programming \cite{aime}, while neurosymbolic techniques \cite{zhang2019itere,qu2019plogicnet} integrate such rules with embedding representations, and TFLEX \cite{lin2023tflex} further adapts them to temporal constraints. Path-based methods, in turn, infer missing relations through random walks \cite{lao2011randomwalk}, with neural variants \cite{yang2017neurallp,qu2021rnnlogic} learning differentiable rules and hybrids \cite{pouya2018rlvlr}, including DeepPath \cite{xiong2017deeppath}, combining them with reinforcement learning or graph neural networks to discern relational patterns. History-based methods complement these paradigms by modeling the temporal evolution of knowledge via event sequences, as seen in RE-NET \cite{jin2020renet} and CyGNet \cite{zhu2021cygnet}, which incorporate recurrent encoders and copy mechanisms, respectively.

The above families highlight two gaps that motivate our approach: the need for path-based reasoning that remains effective under extrapolation and the need to exploit temporal path structure without over-squashing local neighborhoods. In the next section, we introduce CAPRE, a temporal path reasoning framework that operates on accumulated snapshots and is trained with counterfactual samples to directly target these limitations in temporal link prediction.

\vspace{-1em}
\section{\uppercase{Proposed Method}}
\label{sec:method}
\vspace{-1em}
% \subsection{Temporal Knowledge Graphs}
% \vspace{-1em}
A temporal knowledge graph (TKG) is \(\mathbf{G}=(\mathbf{E},\mathbf{R},\mathbf{T},\mathbb{T})\), where \(\mathbf{E}\) is the entity set, \(\mathbf{R}\) the relation set, \(\mathbb{T}\) a discrete set of timestamps, and \(\mathbf{T}\subseteq \mathbf{E}\times \mathbf{R}\times \mathbf{E}\times \mathbb{T}\) the fact set. Each fact is a quadruplet \((s,r,o,t)\in \mathbf{T}\) indicating that relation \(r\) holds between \(s\) and \(o\) at time \(t\). For any \(t\in\mathbb{T}\), the \emph{snapshot} at \(t\) is
\[
  \hat{\mathbf{G}}_{t}=\bigl(\mathbf{E},\mathbf{R},\hat{\mathbf{T}}_{t}\bigr),
  \qquad
  \hat{\mathbf{T}}_{t}=\{(s,r,o,t)\in \mathbf{T}\},
\]
i.e., the subset of facts active exactly at timestamp \(t\). The \emph{accumulated snapshot} up to \(t\) is
\begin{align*}
  \mathbf{G}_{t} &=
  \bigl(\mathbf{E},\mathbf{R},\mathbf{T}_{t},\mathbb{T}_{t}\bigr),
  \mathbb{T}_{t} =
  \{\,t'\in\mathbb{T}\mid t'\le t\,\},\\
  \mathbf{T}_{t} &=
  \{\, (s,r,o,t')\in \mathbf{T}\mid t'\le t \,\}.
\end{align*}
This accumulated snapshot contains all facts observed up to and including time \(t\).
% \vspace{-1em}
% \subsection{Temporal Link Prediction}
% \vspace{-1em}
Given a TKG \(\mathbf{G}=(\mathbf{E},\mathbf{R},\mathbf{T},\mathbb{T})\) and an accumulated snapshot \(\mathbf{G}_t=(\mathbf{E},\mathbf{R},\mathbf{T}_t,\mathbb{T}_t)\) up to time \(t\), temporal link prediction queries take the form \((s,r,?,t)\) and \((?,r,o,t)\). For object prediction, the output is a ranked list \(\mathcal{P}_o=\{\hat{o}_1,\hat{o}_2,\ldots\}\) with
\[
  P\!\big(o=\hat{o}_i \,\big|\, s,r,t,\mathbf{G}_t\big)\ \ge\ P\!\big(o=\hat{o}_{i+1} \,\big|\, s,r,t,\mathbf{G}_t\big)\ \ \forall i,
\]
and analogously \(\mathcal{P}_s\) for subject prediction and \(\mathcal{P}_r\) for relation prediction. From a learning perspective, a parametric model $\hat f_\theta(o=\hat{o} \mid s,r,t,\mathbf{G}_t)$ approximates these timestamp-conditioned probabilities, yielding the empirical ranking $
\hat{\mathcal{P}}_o=\big\{\hat{o}_i\ \big|\ \hat f_\theta(o=\hat{o}_i \mid \ldots)>\hat f_\theta(o=\hat{o}_{i+1} \mid \ldots)\big\},
$
with analogous forms for \(\hat{\mathcal{P}}_s\) and \(\hat{\mathcal{P}}_r\). The conditioning on \(\mathbf{G}_t\) enforces causal consistency by restricting evidence to facts observed up to \(t\).

% Timestamp prediction \((s,r,o,?)\) ranks candidate times \(\mathcal{P}_t=\{\hat{t}_1,\hat{t}_2,\ldots\}\) by likelihood given the event and its history, e.g.,
% \[
% P\!\big(t=\hat{t}_i \,\big|\, s,r,o,\mathbf{G}_{\hat{t}_i}\big)\ \ge\ P\!\big(t=\hat{t}_{i+1} \,\big|\, s,r,o,\mathbf{G}_{\hat{t}_{i+1}}\big)\ \ \forall i,
% \]
% or via a scored surrogate \(\hat f_\theta(t=\hat{t}_i \mid s,r,o,\mathbf{G}_{\hat{t}_i})\). This formulation covers both interpolation (predicting missing facts at a given \(t\) using \(\mathbf{G}_t\)) and extrapolation (predicting future facts/times by evaluating candidates with their corresponding accumulated history).

Within the scope of this work, we present \textbf{CAPRE}, a method that focuses exclusively on temporal link prediction problems involving quadruplets with missing entities, specifically queries of the form \((s, r, ?, t)\) and \((?, r, o, t)\). Without loss of generality, these can be unified into the form \((s, r, ?, t)\) by introducing an inverse relation \(r^{-1}\) and transforming \((?, r, o, t)\) into $(o, r^{-1}, ?, t)$, following established practices in prior research.
Accordingly, our approach centers on approximating the conditional probability distribution $P(\hat{o} \mid s, r, t, \mathbf{G}_t)$. To this end, a candidate-aware subgraph $\mathbb{P}_o(t) = g(\hat{o}, \mathbf{G}_t)$ is introduced which encapsulates the relevant portion of the accumulated snapshot $\mathbf{G}_t$. This concept allows reformulation of the target distribution as $P(\mathbb{P}_o(t) \mid s, r, t)$, thereby reducing the complexity of the conditioning variables.
% To substantiate this, note that the joint probability $P(\mathbb{P}_o(t), \hat{o}, \mathbf{G}_t, s, r, t)$ factorizes as $P(\mathbb{P}_o(t) \mid \hat{o}, \mathbf{G}_t) \cdot P(\hat{o} \mid s, r, t, \mathbf{G}_t) \cdot P(\mathbf{G}_t \mid s, r, t) \cdot P(s, r, t)$, or equivalently $P(\mathbb{P}_o(t), \hat{o}, \mathbf{G}_t \mid s, r, t) = P(\mathbb{P}_o(t) \mid \hat{o}, \mathbf{G}_t) \cdot P(\hat{o} \mid s, r, t, \mathbf{G}_t) \cdot P(\mathbf{G}_t \mid s, r, t)$. Applying the law of total probability yields $P(\mathbb{P}_o(t) \mid s, r, t) = \sum_{\hat{o}} \sum_{\mathbf{G}_t} P(\mathbb{P}_o(t), \hat{o}, \mathbf{G}_t \mid s, r, t) = \sum_{\hat{o}} \sum_{\mathbf{G}_t} P(\mathbb{P}_o(t) \mid \hat{o}, \mathbf{G}_t) \cdot P(\hat{o} \mid s, r, t, \mathbf{G}_t) \cdot P(\mathbf{G}_t \mid s, r, t)$. Since $\mathbf{G}_t$ is deterministically derived from $s$, $r$, and $t$, we have $P(\mathbf{G}_t \mid s, r, t) = 1$, eliminating the summation over $\mathbf{G}_t$ and simplifying to $\sum_{\hat{o}} P(\mathbb{P}_o(t) \mid \hat{o}, \mathbf{G}_t) \cdot P(\hat{o} \mid s, r, t, \mathbf{G}_t)$. Furthermore, as $\mathbb{P}_o(t)$ is defined via the mapping $g$, the term $P(\mathbb{P}_o(t) \mid \hat{o}, \mathbf{G}_t)$ is deterministic, yielding $P(\mathbb{P}_o(t) \mid s, r, t) = \sum_{\hat{o}} P(\hat{o} \mid s, r, t, \mathbf{G}_t)$. For a fixed $\mathbb{P}_o(t)$, there exists a unique $\hat{o}$, further reducing to $P(\mathbb{P}_o(t) \mid s, r, t) = P(\hat{o} \mid s, r, t, \mathbf{G}_t)$, thus establishing the equivalence.

\vspace{-1em}
\subsection{Overview}
\vspace{-1em}

\begin{figure*}[htb]
  \centering
  \includegraphics[width=0.7\textwidth]{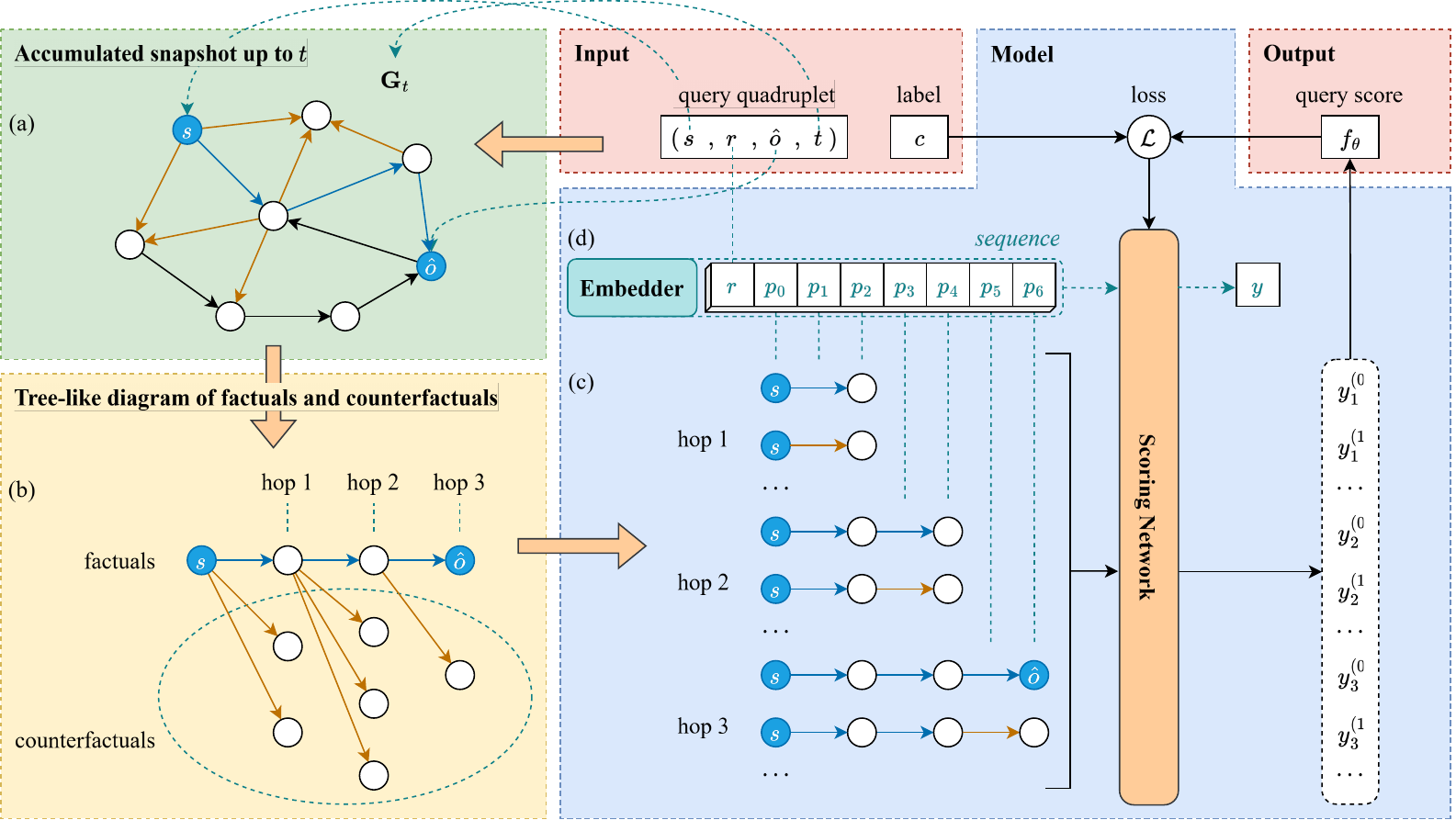}
  \caption{Overview of CAPRE. \scriptsize{(a) For each query quadruplet \((s, r, \hat o, t)\), counterfactual sampling traces paths from the subject \(s\) to the candidate object \(\hat o\) within the accumulated snapshot \(\mathbf{G}_t\), with blue arrows marking factual relations and orange ones showing counterfactual deviations. (b) Each hop along the factual path forms a factual sample, while replacing a node with an alternative neighbor yields a counterfactual sample diverging from that path. (c) The reasoning network scores all samples and aggregates them into a final prediction, which contributes to the training loss according to the input label for model updates. (d) At the implementation level, each path is represented as a sequence of entity–relation embeddings and processed by a Transformer to produce a scalar score.}}
  \label{fig:overview}
\end{figure*}

For a query \((s,r,?,t)\), we express the target conditional distribution as a mixture over graph distances from the core \((s,r,t)\), with decreasing mixture weights:
\[
  P(\mathbb{P}_o(t)\mid s,r,t)\approx\sum_{\Delta\ge 0}\alpha_{\Delta}\,P(\mathbb{P}_o^{\Delta}\mid s,r,t),\quad \alpha_{\Delta}>\alpha_{\Delta+1}.
\]
We retain only the leading term \(\alpha_{0}P(\mathbb{P}_o^{0}(t)\mid s,r,t)\) and identify \(\mathbb{P}_o^{0}(t)\) with the set of shortest paths between \(s\) and \(\hat{o}\) in \(\mathbf{G}_t\), i.e., \(p_t(s,\hat{o})\) (denote \(p_o\)). Hence the target becomes \(P(p_o\mid s,r,t)\), and the required paths are obtained as in \S\ref{subsec:path-explore}.

\vspace{-1em}
\paragraph{Training and Inference.}
Our method learns to generate the path \(p=\{p_0=s,p_1=r_0,p_2=o_0,\dots,p_{2\ell}=\hat{o}\}\) by next-step prediction:
\[
  P(p_i\mid p_{i-1},\dots,p_0),\qquad
  p_i=\arg\max_{e_j\in \mathbf{P}_i}s(e_j).
\]
Unlike uniform-negative sampling~\cite{transe,han2023optrans,yang2024doesnegativesamplingmatter,sun2019rotate}, CAPRE builds \emph{counterfactual} sets \(\mathbf{P}_i\) of hard, plausible distractors similar to the ground-truth \(\hat{p}_i\), measuring similarity via an embedding-based score between \((\hat{p}_{2\ell},\hat{p}_{2\ell+1})\) and each \(e_j\) (not \(\hat{p}_i\)) to avoid leakage. The algorithm restricts counterfactuals to entity positions (relations fixed) with details provided in \S\ref{subsec:cf-sampling}. Our main scoring network is conditioned on the path's prefix \(\{p_{i-1},\dots,p_0\}\) under relation \(r\). Details on this model's architecture and loss function are given in \S\ref{subsec:network} and \S\ref{subsec:loss}, respectively.
% \vspace{-1em}
% \paragraph{Inference.}
For a given \((s,r,\hat{o},t)\), the proposed method extracts a shortest path \(p_o\subset\mathbf{G}_t\), evaluates each \(p_i\) against its \(\mathbf{P}_i\), and aggregates node-level preferences into the scalar \(\hat{f}_{\theta}(s,r,\hat{o},t)\); test-time \(\mathbf{P}_i\) are generated by the same counterfactual sampler.

\vspace{-1em}
\subsection{Path Exploration}
\label{subsec:path-explore}
\vspace{-1em}

Because CAPRE hinges on shortest-path information, the first step is to extract such paths efficiently. Given the difficulty of assigning reliable edge weights in the accumulated snapshot \(\mathbf{G}_t\) and the fact that the target \(\hat{o}\) is known a priori, we adopt a bidirectional breadth-first search (BFS), starting simultaneously from \(s\) and \(\hat{o}\), to locate a minimum-hop path before any further processing.

\vspace{-1em}
\paragraph{Exploration Method.} To enhance scalability in large temporal graphs where bidirectional BFS may still incur high branching, a decaying fanout mechanism is introduced to prune exploration by limiting the number of neighbors expanded at each depth. Given parameters $F$ (initial fanout) and $\lambda \in (0,1]$ (decay rate), the effective fanout at depth $k$ from either source is $\lfloor F \cdot \lambda^{k} \rfloor$. For each node $u$ at depth $k$, this algorithm selects the $\lfloor F \cdot \lambda^{k} \rfloor$ most recent incident edges (with timestamps $\le t$) from $\mathbf{T}_t$, prioritizing recency to favor temporally relevant paths.

\vspace{-1em}
% \paragraph{Complexity analysis.} Let $\bar{d}$ be the average degree of $\mathbf{G}_t$ and $K$ the hop-length of the shortest path between $s$ and $\hat{o}$. The decaying fanout caps branching at each depth $k$ to $O\left(F \cdot \lambda^{k}\right)$, yielding an average of $O\left(\sum_{k=0}^{K / 2} F \cdot \lambda^{k}\right)$ vertices per level, which sums to $O\left(\frac{F}{1 - \lambda}\right)$ for $\lambda < 1$. Time complexity is thus $O\left(\frac{F}{1 - \lambda} \cdot \bar{d}\right)$ for edge examinations across both directions, while space is $O\left(\frac{F}{1 - \lambda}\right)$ for storing pruned frontiers and predecessors. Compared to non-decaying bidirectional BFS at $O\left(\bar{d}^{K / 2 + 1}\right)$, this provides exponential savings when $\lambda < 1$ limits deep exploration, at the potential cost of approximating rather than guaranteeing shortest paths.

\paragraph{Complexity analysis.} The algorithm employs bidirectional search with a decaying branching factor $F \cdot \lambda^k$, where frontiers meet at approximate depth $K/2$. The node count at layer $k$ follows $N(k) \approx F^k \lambda^{k^2/2}$, peaking at the intersection boundary $\hat{N} \approx F^{K/4}$ where the effective branching factor approaches unity. Thus, the total time complexity is bounded by $O(K \cdot F^{K/4})$, with space complexity similarly constrained to $O(F^{K/4})$. This yields a significant exponential reduction compared to the $O(F^{K/2})$ complexity of standard bidirectional BFS, guaranteeing superior efficiency for any initial branching factor $F \ge 5$.

\vspace{-1em}
\subsection{Counterfactual Sampling}
\label{subsec:cf-sampling}
\vspace{-1em}

From the shortest factual path \(p_o\) of a candidate \((s,r,\hat{o},t)\) obtained from exploration, CAPRE then constructs a compact counterfactual set \(\mathbf{P}\) by perturbing only entity positions along \(p_o\). Entities lie at even indices \(i=2j\), each with a budgeted subset \(\mathbf{P}_i\)
as $\mathbf{P}=\bigcup_{i\in\{2,4,\dots\}}\mathbf{P}_i$ with $|\mathbf{P}_i|\le C$.
% (at most \(C\) alternatives):
% \[
%   \mathbf{P}=\bigcup_{i\in\{2,4,\dots\}}\mathbf{P}_i,\qquad |\mathbf{P}_i|\le C.
% \]
For a fixed \(i\), a different \(p_i\) is sampled while keeping the prefix up to \(p_{i-1}\) and the relation slot \(r_i\) unchanged. The feasible sampling space is the local neighborhood of \(p_{i-1}\), so every counterfactual remains a valid path.

A per-hop proximity measure must be instantiated to support the counterfactual finding. Let \(h_{\phi}:\mathcal{G}\!\to\!\mathbb{H}\) be a KG embedding and \(d_r:\mathbb{H}\times\mathbb{H}\!\to\!\mathbb{R}\) a relation-aware score. For hop \(i\) with factual entity \(o_i\) and prefix \((o_{i-1},r_i)\), define the relation-conditioned distance to a candidate \(u\) by the absolute score difference
\begin{equation}
  \label{eq:cf-dist-def}
  d(o_i,u)=\big|\,d_{r_i}(o_{i-1},o_i)-d_{r_i}(o_{i-1},u)\,\big|,
\end{equation}
which is the scalar case of a \(p\)-norm discrepancy. Candidates are restricted to the same relation type to preserve hop semantics:
\[
  \mathcal{C}_i=\big\{\,u\in \mathcal{N}(o_{i-1})\ \big|\ (o_{i-1},r_i,u)\in\mathcal{E},\ u\neq o_i\big\},
\]
and the method retains the top-\(C\) nearest neighbors
\[
  \mathbf{P}_i=\operatorname{Top}\text{-}C\!\left(\arg\!\operatorname{sort}_{u\in\mathcal{C}_i} d(o_i,u)\right).
\]
% With translational embeddings (e.g., TransE), \(d_{r_i}(o_{i-1},u)=\|\mathbf{h}_{o_{i-1}}+\mathbf{r}_i-\mathbf{h}_u\|_2\), so selection is equivalent to nearest-neighbor search around \(\mathbf{h}_{o_{i-1}}+\mathbf{r}_i\); when \(\mathbf{h}_{o_{i-1}}+\mathbf{r}_i\approx \mathbf{h}_{o_i}\), a practical proxy is
% \[
% d(o_i,u)\approx \|\mathbf{h}_{o_i}-\mathbf{h}_u\|_2,
% \]
% which avoids re-evaluating \(d_{r_i}\) and accelerates retrieval.
For interpretability, distances are converted to similarities by negation: \(s(o_i,u)=-d(o_i,u)\).

% To prevent information leakage, embeddings used to compute \(\mathbf{H}=h_{\phi}(\mathcal{G})\) are trained on an earlier cutoff \([0,t_0]\) while the sequential model is trained on \((t_0,t_1]\) with \(0<t_0<t_1\). This decoupling ensures \(\mathbf{H}\) does not encode interactions from \((t_0,t_1]\), encouraging the reasoning network to rely on structural/temporal patterns rather than memorized signals. Unless stated otherwise, we apply the above distance (Eq.~\ref{eq:cf-dist-def}) with relation-filtered \(\mathcal{C}_i\) and budget \(C\).

\vspace{-1em}
\subsection{Scoring Network}
\label{subsec:network}
\vspace{-1em}

\begin{figure*}[htb]
  \centering
  \includegraphics[width=0.7\linewidth]{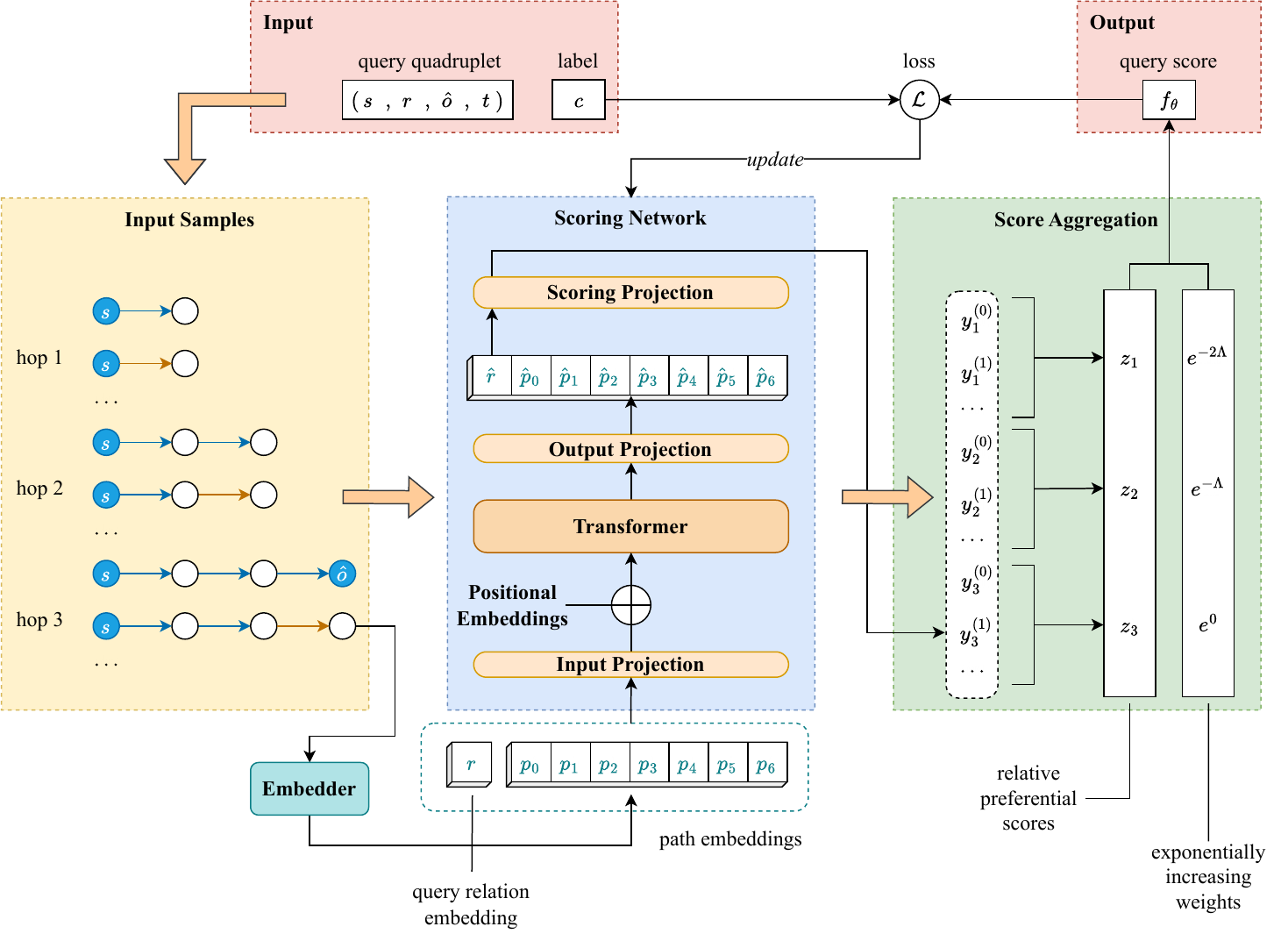}
  \caption{
    Scoring network. \scriptsize{Given a query quadruple \((s, r, \hat o, t)\) and its label \(c\), a set of input samples is generated via counterfactual sampling.}
    %Every path is encoded as a sequence of alternating node and relation embeddings, with the embedding of the query relation prepended to the sequence. Each sequence is input to the scoring network, resulting in the corresponding path score. Path scores within a hop are aggregated into relative preferential scores, which are subsequently weighted by exponentially increasing factors and combined to yield the final query score. During training, this aggregate score is used to update model parameters in accordance with the training label.
  }
  \label{fig:model}
\end{figure*}

Counterfactual sampling (Fig.~\ref{fig:overview}) yields, for each entity position on the factual path \(p_o\) of target \(\hat{o}\), local sets \(\{\mathbf{P}_i\}\). Enumerating root-to-node paths over this tree produces sequences with hop counts \(\ell\in\{2,\ldots,K\}\). Each sequence is mapped (via \(h_{\phi}\)) to alternating entity–relation embeddings with the query relation \(r\) prepended, lightweight positional encodings are added, and a non-causal Transformer produces contextualized token states. The representation at the prepended \(r\) token summarizes the sequence, and a small MLP outputs its path score \(y^{(\ell,m)}\).
Non-causal attention is employed intentionally because the task is to discriminate fully observed factual sequences from counterfactual ones rather than auto-regressively predict the next token; later tokens are therefore allowed to attend to earlier ones and \textit{vice versa}.
% Non-causal attention is used because the task is to discriminate fully observed factual against counterfactual sequences rather than auto-regress.
% Non-causal attention is employed intentionally because later tokens are allowed to attend to earlier ones and \textit{vice versa}, since the task is to discriminate a fully observed sequence as factual or counterfactual rather than to autoregressively predict its next element.
% This relaxes the causal constraint common in prior sequential path-reasoning models and aligns the attention pattern with the discrimination objective.
For hop \(\ell\), let \(\{y^{(\ell,m)}\}_{m=0}^{n_\ell-1}\) contain one factual (\(m{=}0\)) and \(n_\ell-1\) counterfactual paths. CAPRE then computes a groupwise preference via the z-score \(\hat{z}_\ell=(y^{(\ell,0)}-\mu_\ell)/\sigma_\ell\), where \(\mu_\ell\) and \(\sigma_\ell\) are the mean and standard deviation of \(y^{(\ell,m)}\) over \(m=1,\ldots,n_\ell-1\). Standardized preferences are then combined across hops with the previously defined hop weights to yield the final query score \(f_{\theta}(s,r,\hat{o},t)\), which ranks \(\hat{o}\) for \((s,r,?,t)\). An illustration for this network is given in Figure \ref{fig:model}.

\vspace{-1em}
\subsection{Loss Function}
\label{subsec:loss}
\vspace{-1em}

The sequential model produces \(z\)-score preferences used for training. Random large spikes in these preferential scores, which can be attributed to noisy counterfactuals constructed by entities with high embedding affinity but no real interaction, are damped by passing \(\hat{z}\) through the inverse hyperbolic sine to create the normalized score $z_{\ell} = \operatorname{arcsinh}(\hat{z}_{\ell})$.
The normalized scores $z_{\ell}$ are aggregated across hop lengths $\ell$ using normalized, exponentially increasing weights with scale \(\Lambda>0\): \(\gamma_{\ell}\propto\exp(\Lambda(\ell-1))\), normalized over \(\ell\in\{1,\ldots,K\}\), to produce the final score \(f_{\theta}(s, r, \hat{o}, t) = \sum_{\ell=1}^{K} \gamma_{\ell}\, z_{\ell}\).
The loss function against binary label \(c\in\{0,1\}\) is calculated as $\mathcal{L} = (1 - 2c)\, f_{\theta}$.
% \begin{align}
%   \label{eq:train-loss}
%   \mathcal{L}
%   &= -\,\Big[c\, f_{\theta} + (1-c)\,(-f_{\theta})\Big]\nonumber\\
%   &= (1 - 2c)\, f_{\theta},
% \end{align}
Dropout is applied to the Transformer and scorer modules. Conceptually, a candidate query's factual path is ranked against counterfactual paths generated from itself; the counterfactuals serve as group references for relative scoring in the sense of GRPO. This applies to positive and negative candidates, with only the label $c$ differing: the model maximizes the positive relative score and minimizes negatives.

\vspace{-1em}
\section{\uppercase{Experiments}}
\label{sec:exp}
\vspace{-1em}

\subsection{Implementation Details}
\vspace{-1em}
All experiments are conducted in Python~3.11 with PyTorch~2.4 and CUDA~12.2, while heavy computes related to path exploration and counterfactual sampling leverage high-speed C++ implementation on GNU GCC 13.2.1. \textsc{TransE} \cite{transe} is utilized to learn the initial embedding space \(\mathbb{H} \equiv \mathbb{R}^{256}\). Unless otherwise noted, training and evaluation are executed on a Linux server equipped with an Intel Core i7--10700K (3.8\,GHz), 32\,GB RAM, and an NVIDIA GeForce RTX~3070 GPU.
The main hyperparameters used throughout the study are summarized in Table~\ref{tab:hyperparams}.
% These govern the path-sampling procedure (maximum hop count and fanout), the exponential decay applied when aggregating multi-hop evidence, the counterfactual sampling budget, the auxiliary decay term in the loss, and the hidden dimensionality shared between embeddings and the sequential scorer.
\begin{table}[t]
  \centering
  \setlength{\tabcolsep}{6pt}
  \renewcommand{\arraystretch}{1.15}
  {\tiny
    \begin{tabular}{lll}
      \toprule
      \textbf{Hyperparameter} & & \textbf{Value} \\
      \midrule
      Max hop & \(K\) & 5 \\
      Max fanout of path sampling & \(F\) & 100 \\
      Decay factor & \(\lambda\) & 0.3 \\
      Counterfactual budget & \(C\) & 20 \\
      Hop-weight scale & \(\Lambda\) & 0.5 \\
      Hidden dimension & \(D\) & 256 \\
      \bottomrule
  \end{tabular}}
  \caption{Hyperparameter settings used across experiments, unless otherwise stated.}
  \label{tab:hyperparams}
\end{table}
For the sequential scoring network, the proposed approach makes use of a Transformer encoder with 6 layers and 4 attention heads per layer while dropout is set to 0.1. This network is optimized with Adam optimizer on a learning rate of \(1\times10^{-3}\) for 100 epochs. Unless otherwise specified, these settings are kept fixed for all reported results to ensure comparability across datasets and ablations.\footnote{The code is available at \url{https://github.com/HaiDang2001VN/capre}.}

\vspace{-1em}
\subsection{Datasets}
\vspace{-1em}

% To comprehensively evaluate the effectiveness of CAPRE, we conduct experiments on four widely-adopted TKG datasets that span diverse domains and exhibit varying temporal characteristics.
% These datasets provide a robust testbed for assessing temporal link prediction performance across different scales, time granularities, and domain-specific challenges.
% \subsubsection{Dataset overview.}
Our experimental evaluation encompasses four benchmark datasets: ICEWS14, ICEWS18, ICEWS05-15 \cite{icews}, and GDELT \cite{gdelt}. Their key statistics, including entity and relation counts, temporal granularity, and data splits, are summarized in Table~\ref{tab:dataset_stats}.

% Collectively, these datasets capture a broad spectrum of TKGs, ranging from international political event tracking to large-scale, real-time news monitoring with time resolutions spanning from daily to sub-hourly intervals.

% \textbf{ICEWS datasets.} The Integrated Crisis Early Warning System (ICEWS) datasets \cite{icews} - comprising ICEWS14, ICEWS18, and ICEWS05-15 - capture international political events and crises. ICEWS14 contains events from 2014 with daily granularity while ICEWS18 extends this temporal scope with events from 2018. ICEWS05-15 provides the longest temporal coverage, spanning from 2005 to 2015, making it particularly suitable for evaluating long-term temporal reasoning capabilities.

% \textbf{GDELT dataset.} The Global Database of Events, Language, and Tone (GDELT) \cite{gdelt} represents one of the most comprehensive collections of global events, monitoring worldwide developments through real-time data ingestion. This dataset is characterized by its exceptional density, containing over 1.5 million facts with only 7,691 entities and 240 relations, creating a unique challenge for temporal reasoning models due to its high connectivity and temporal complexity.

\begin{table*}[htb]
  \centering
  \scriptsize
  \setlength{\tabcolsep}{2pt}
  \renewcommand{\arraystretch}{1.15}
  \begin{tabular}{lccccccc}
    \hline
    Dataset & \# Entities & \# Relations & \# Timestamps & Time granularity & \# Train facts & \# Validation facts & \# Test facts \\
    \hline
    ICEWS14    & 7,128  & 230 & 365   & 24 h     & 74,845   & 8,514   & 7,371   \\
    ICEWS18    & 23,033 & 256 & 304   & 24 h     & 373,018  & 45,995  & 49,545  \\
    ICEWS05-15 & 10,488 & 251 & 4,017 & 24 h     & 368,868  & 46,302  & 46,159  \\
    GDELT      & 7,691  & 240 & 2,751 & 15 mins  & 1,734,399 & 238,765 & 305,241 \\
    \hline
  \end{tabular}
  \caption{Statistics of the TKG datasets: distinct entities, relations, timestamps, and facts per split; time granularity is the minimum timestamp spacing.}
  \vspace{-1em}
  \label{tab:dataset_stats}
\end{table*}

% General Knowledge Datasets. YAGO and WIKI provide temporal extensions of general knowledge repositories. YAGO, derived from the YAGO3 knowledge base, focuses on factual information with temporal validity periods. WIKI, extracted from Wikipedia data, represents evolving encyclopedic knowledge.

% \subsubsection{Dataset partitioning.}
% Following established protocols in temporal knowledge graph research, we partition each dataset chronologically to maintain temporal integrity and simulate realistic prediction scenarios. The datasets are split into training, validation, and test sets based on timestamps, ensuring that all facts in the validation and test sets occur after those in the training set. This chronological partitioning is essential for extrapolation tasks, as it prevents information leakage from future timestamps during model training.

\vspace{-1em}
\subsection{Evaluation Metrics and Baselines}
\vspace{-1em}
We evaluate all models using Mean Reciprocal Rank (MRR) and Hit-rate (Hits@$k$ with $k \in \{1,3,10\}$), which are standard ranking metrics for temporal link prediction on knowledge graphs. As baselines, we compare our proposed method against several state-of-the-art TKG reasoning approaches, which can be fundamentally categorized based on their reasoning settings and methodological approaches:

% In our experimental evaluations, the predictive performance of our proposed approach as well as the baselines is quantified by Mean Reciprocal Rank (MRR) and Hit-rate (Hits@$k$). Among them, MRR measures how well a model positions the first correct answer in a ranked list by averaging the reciprocal of its rank across all queries. MRR ranges from 0 to 1, with higher values indicating that correct answers appear earlier in the ranking. On the other hand, Hits@$k$ evaluates the model's precision at different cut-off points by measuring the fraction of queries where the correct answer appears within the top $k$ results. This metric reflects how accurately the model predicts relationships between entities when limited to the top $k$ candidates.

% \vspace{-1em}
% \subsection{Baselines}
% \vspace{-1em}
% TKG reasoning methods are typically designed for one of two distinct settings: interpolation reasoning, which infers missing facts within the historical time range, or extrapolation reasoning, which predicts unknown facts beyond the observed temporal horizon. Based on their methodological paradigms, these baselines encompass embedding-based, logical/path-based, and history-based methods that exploit different facets of TKG structure and dynamics.

\vspace{-1em}
\paragraph{Embedding-based methods} including TA-DistMult~\cite{garciaduran2018tadistmult}, TNTComplEx~\cite{lacroix2020tcomplex}, and EvoKG~\cite{park2022evokg}, primarily designed for interpolation reasoning, extend static KGEs to capture temporal patterns by learning continuous vector representations that incorporate time as auxiliary features in scoring functions.
% These approaches exhibit substantially inferior performance across all benchmark datasets, with considerable performance disparities relative to extrapolation-focused methods.

\vspace{-1em}
\paragraph{Logical and path-based methods} including TLogic~\cite{liu2022}, xERTE~\cite{han2021explainable}, CEN~\cite{li2022cen}, and RPC~\cite{liang2023rpc}, designed for extrapolation reasoning, exploit structured reasoning over temporal facts.
% These models typically learn symbolic rules, employ hierarchical policies, or construct multi-hop temporal paths, aiming to capture generalizable patterns of fact progression and infer future events. Despite their relative strength, these symbolic and path-centric frameworks remain encumbered by rigid rule boundaries and fixed reasoning trajectories, which can restrict their expressivity and adaptation to complex, real-world event dynamics.

\vspace{-1em}
\paragraph{History-based methods} including
% CyGNet~\cite{zhu2021cygnet}, TITer~\cite{sun2021}, RE-NET~\cite{jin2020renet}, RE-GCN~\cite{li2021regcn}, GHT~\cite{ght},
HTCCN~\cite{htccn}, HGLS~\cite{zhang2023hgls}, and TaReT~\cite{taret}, also designed for extrapolation reasoning, explicitly encode the evolutionary trajectories of entities and relations through historical observation sequences.
% The group includes some of the most competitive recent models, such as TaReT and HTCCN, which attain the second-best scores on several benchmarks—most notably, TaReT performs best when extending to Hit@10 on ICEWS18 and GDELT. Nevertheless, history-based models still trail logic/path-based methods in some scenarios and remain consistently outperformed by our method across all splits.

\vspace{-1em}
\paragraph{LLM-based methods} including GenTKG~\cite{liao2024gentkg}, G2S~\cite{chen2025g2s}, and DyCo-LLM~\cite{tang2025dyco}, introduce a semantic reasoning paradigm to the extrapolation task. Unlike purely structural models, these approaches leverage the pre-trained knowledge of Large Language Models (LLMs) to interpret historical facts as textual sequences, utilizing techniques such as retrieval-augmented generation and in-context learning to infer future links. Due to these methods making extensive use of \textit{external} knowledge distilled inside the LLMs, we only include them for reference.
% While GenTKG and G2S demonstrate strong generalization capabilities—particularly on dense datasets like ICEWS14 and GDELT where semantic patterns are prominent—they generally lag behind specialized history-based models like CAPRE in pure link prediction metrics within this structural benchmark setting.

\vspace{-1em}
\subsection{Results}

\paragraph{Comparative analysis.}
\vspace{-1em}

\begin{table*}[t]
  \centering
  \setlength{\tabcolsep}{2pt}
  \renewcommand{\arraystretch}{1.15}
  {\scriptsize
    \begin{tabular}{l|cccc|cccc|cccc|cccc}
      \toprule
      \multirow{2}{*}{Model} &
      \multicolumn{4}{|c|}{ICEWS14} &
      \multicolumn{4}{c|}{ICEWS05-15} &
      \multicolumn{4}{c|}{ICEWS18} &
      \multicolumn{4}{c}{GDELT} \\
      \cmidrule(lr){2-5}\cmidrule(lr){6-9}\cmidrule(lr){10-13}\cmidrule(lr){14-17}
      & MRR & H@1 & H@3 & H@10 & MRR & H@1 & H@3 & H@10 & MRR & H@1 & H@3 & H@10 & MRR & H@1 & H@3 & H@10 \\
      \midrule
      % \multicolumn{17}{l}{\textbf{Embedding-based methods}} \\
      TA-DistMult  & 26.47 & 17.09 & 30.22 & 45.41 & 24.31 & 14.58 & 27.92 & 44.21 & 16.75 &  8.61 & 18.41 & 33.59 & 11.17 &  5.09 & 11.58 & 22.65 \\
      TNTComplEx   & 32.12 & 23.35 & 36.03 & 49.13 & 27.54 & 19.52 & 30.80 & 42.86 & 21.23 & 13.28 & 24.02 & 36.91 &   --  &   --  &   --  &   --  \\
      EvoKG        & 27.18 &   --  & 30.84 & 47.67 &   --  &   --  &   --  &   --  & 29.28 &   --  & 33.94 & 50.09 & 19.28 &   --  & 20.55 & 34.44 \\
      \midrule
      % \multicolumn{17}{l}{\textbf{Logic / path-based methods}} \\
      TLogic       & 42.50 & 33.20 & 47.60 & 60.30 & 47.00 & 36.20 & 53.10 & 67.40 & 29.60 & 20.40 & 33.60 & 48.10 & 19.80 & 12.20 & 21.70 & 35.60 \\
      xERTE        & 40.79 & 32.70 & 45.67 & 57.30 & 46.62 & 37.84 & 52.31 & 63.92 & 29.31 & 21.03 & 33.51 & 46.48 & 19.45 & 11.92 & 20.84 & 34.18 \\
      RPC          & 44.55 & 34.87 & 49.80 & 65.08 & 51.14 & 39.47 & 57.11 & 71.75 & 34.91 & 24.34 & 38.74 & \underline{55.89} & 22.41 & 14.42 & 24.36 & \underline{38.33} \\
      \midrule
      % \multicolumn{17}{l}{\textbf{History-based methods}} \\
      % CyGNet       & 32.73 & 23.69 & 36.31 & 50.67 & 34.97 & 25.67 & 39.09 & 52.94 & 24.93 & 15.90 & 28.28 & 42.61 & 18.05 & 11.13 & 19.11 & 31.50 \\
      % TITer        & 36.06 & 27.51 & 40.16 & 52.05 & 38.11 & 26.83 & 44.43 & 59.44 & 25.34 & 18.09 & 28.17 & 38.95 & 15.75 & 10.94 & 15.74 & 25.37 \\
      % RE-NET       & 35.71 & 26.79 & 39.57 & 52.81 & 39.11 & 29.04 & 44.10 & 58.90 & 26.88 & 17.70 & 30.35 & 45.04 &  --  &  --  &  --  &  --  \\
      % RE-GCN       & 36.08 & 27.30 & 39.89 & 53.01 & 39.89 & 30.10 & 44.63 & 56.98 & 27.34 & 18.44 & 30.48 & 44.85 & 19.07 & 12.16 & 20.20 & 32.39 \\
      % GHT          & 37.40 & 27.77 & 41.66 & 56.19 & 41.50 & 30.79 & 46.85 & 62.73 & 27.40 & 18.08 & 30.76 & 45.76 & 20.04 & 12.68 & 21.37 & 34.42 \\
      HTCCN        & 45.39 & \underline{36.58} & 50.84 &  --   & 51.94 & \underline{40.32} & 57.79 &  --   & \underline{35.63} & \underline{24.90} & \underline{39.26} &  --   & 23.46 & 15.18 & 25.21 &  --   \\
      HGLS         & 47.00 & 35.06 &  --   & \underline{70.41} & 46.21 & 35.32 &  --   & 67.12 & 29.32 & 19.21 &  --   & 49.83 & 19.04 & 11.79 &  --   & 33.23 \\
      TaReT & \underline{47.56} & 36.04 & \underline{51.03} & 69.32 & \underline{52.39} & 39.23 & \underline{58.69} & \underline{72.63} & 34.98 & 24.68 & 38.74 & \textbf{56.76} & \underline{23.03} & \underline{15.26} & \underline{24.63} & \textbf{39.42} \\
      \midrule
      %   \multicolumn{17}{l}{\textbf{LLM-based methods}} \\
      GenTKG       & 43.50 & 34.20 & 48.10 & 62.50 & 49.20 & 38.50 & 55.10 & 70.20 & 33.10 & 23.50 & 37.20 & 52.10 & 22.50 & 14.80 & 23.10 & 35.20 \\
      G2S          & 42.90 & 32.80 & 47.50 & 62.00 & 50.10 & 39.20 & 56.30 & 71.50 & 32.50 & 22.90 & 36.80 & 51.00 & 20.80 & 13.50 & 21.90 & 34.50 \\
      DyCo-LLM     & 41.50 & 31.20 & 46.50 & 61.00 &  --   &  --   &  --   &  --   & 30.20 & 20.50 & 34.00 & 49.50 & 19.50 & 12.20 & 20.50 & 33.00 \\
      \midrule
      % \multicolumn{17}{l}{\textbf{Our method}} \\
      \textbf{CAPRE} & \textbf{58.74} & \textbf{52.06} & \textbf{54.90} & \textbf{85.73} & \textbf{65.13} & \textbf{53.76} & \textbf{70.10} & \textbf{92.73} & \textbf{51.34} & \textbf{50.59} & \textbf{50.62} & 50.67 & \textbf{31.01} & \textbf{23.43} & \textbf{27.44} & 36.24 \\
      \bottomrule
  \end{tabular}}
  \caption{Results on temporal knowledge graph benchmarks. Columns are grouped by dataset, including ICEWS14, ICEWS05-15, ICEWS18 and GDELT, as well as evaluation metrics such as MRR and Hits@\{1,3,10\}. \textbf{Bold} indicates the best per column; \underline{underlines} indicate the second best.}
  \vspace{-1em}
  \label{tab:comparative}
\end{table*}

Table~\ref{tab:comparative} reveals a consistent ordering across method families where embedding baselines are weakest while logic- and path-based and history-based approaches provide stronger results, and our method ranks first in nearly all columns with the most pronounced gains at MRR and Hits@$1$ while remaining competitive at deeper cutoffs. On ICEWS14 and ICEWS05-15, the combination of counterfactual path sampling and a non-causal scoring network shifts the efficiency frontier upward by improving accuracy at the top of the list without sacrificing top $k$ recall. The same pattern holds on ICEWS18, where the three hit-rate metrics cluster tightly, which indicates a decisive scorer that concentrates probability on a small set of plausible objects. On GDELT, the proposed algorithm attains the best values in MRR and in Hits@$1$ and Hits@$3$, while TaReT and RPC lead at Hits@$10$, which aligns with our design goal to prioritize reliable early ranking under rapid temporal dynamics while preserving strong depth. Baseline numbers follow prior reports for GHT~\cite{ght}, TaReT~\cite{taret}, and HTCCN~\cite{htccn} to ensure comparability.

\vspace{-1em}
\paragraph{Temporal performance evaluations.}

% \begin{figure}
%     \centering
%     \includesvg[width=1\linewidth]{figures/temporal_metrics_14.svg}
%     \caption{Performance of our model measured under various metrics for the prediction of future events in the test split of ICEWS14 dataset, broken down to individual timestamps.}
%     \label{fig:temporal-14}
% \end{figure}

% % \paragraph{}

\begin{figure}
  \centering
  \includegraphics[width=1\linewidth]{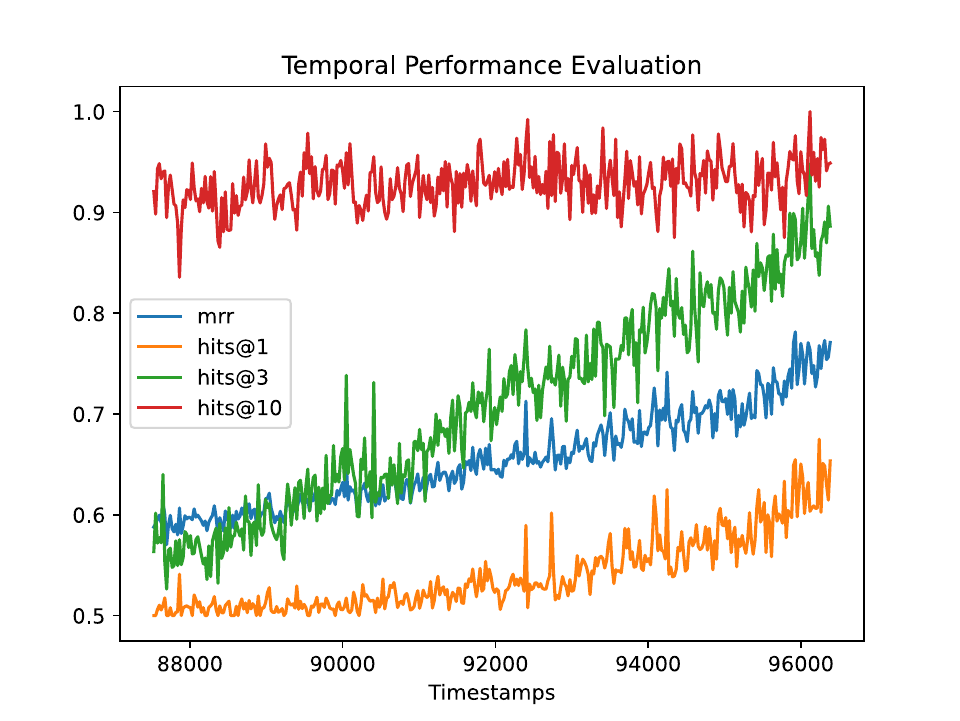}
  \caption{Performance of our model measured under various metrics for the prediction of future events in the test split of the ICEWS05-15 dataset, broken down to individual timestamps.}
  \label{fig:temporal-05-15}
\end{figure}

Figure~\ref{fig:temporal-05-15} shows two stable phenomena with the test split starting at timestamp 88,000. First, Hits@$10$ stabilizes near $93\%$, indicating that high-quality candidates are consistently surfaced across the horizon. Second, precision-oriented metrics rise from the start to the end of the split: Hits@$1$ increases by about $10\%$, MRR by nearly $20\%$, and Hits@$3$ by roughly $30\%$.
% This monotonic improvement aligns with inference time aggregation of multi hop path based signals \cite{das2018minerva,yang2017neurallp}. As time advances, newly observed interactions enrich the local subgraph around a query, increasing the number and diversity of supportive paths and reducing near ties among plausible candidates.% \cite{trivedi2017knowevolve,jin2020renet}.
This monotonic improvement is due to the enriching interactions over time as new observations are integrated with evolving timestamps
% \cite{trivedi2017knowevolve,jin2020renet},
\cite{trivedi2017knowevolve,jin2020renet},
which provide informative signals to the scoring network as more counterfactual paths are available.
In contrast, many temporal predictors degrade beyond the training window due to distribution shift
% \cite{gama2014conceptdrift,lu2020conceptdrift}.
\cite{lu2020conceptdrift}.
CAPRE instead reasons over the up-to-date snapshot, so new interactions become evidence rather than noise, which explains the upward trends and implies less frequent retraining and improved robustness while sustaining broad candidate quality and sharpening early rank choices.% \cite{das2018minerva,yang2017neurallp,li2021regcn,zhu2021cygnet}.

\vspace{-1em}
\section{\uppercase{Conclusion}}
\label{sec:conc}
\vspace{-1em}

In this work, we address temporal link prediction with CAPRE, a methodological framework built upon a path-based reasoning approach that searches locally around the shortest factual path for oversmoothing-vulnerable counterfactuals. The method embeds each path
% as an alternating sequence of entity–relation tokens
with a classical embedding
and uses a
% non-causal Transformer as
Transformer-based
scoring network to assign the factual path a
% relative
preference score
relative to the counterfactual paths.
% In the end, CAPRE mitigates over-squashing by training the scoring network against highly similar counterfactuals and leverages temporal accumulation as interactions become traversable structure which improves extrapolative performance as future context grows.
This training mechanism allows CAPRE to mitigate the impact of embedding's oversmoothing and distinguish neighboring entities.
% This algorithm
The method
yields an improvement of over ten percent on all discriminative metrics, including MRR and Hits@$1$, while also achieving a less substantial gain of approximately 8\% for Hits@$3$.

% \paragraph{Future Work}
% \vspace{-1em}
% Several limitations persist in our solution, including dependence on learned embeddings for seeding counterfactuals and initializing tokens, which weakens fully inductive generalization, and specialization to temporal knowledge graphs rather than broader heterogeneous networks, along with practical costs from large neighborhoods and sensitivity to sparse regions. Therefore, the future work should focus on exploring local subgraph encoders and scalable random-walk representations to reduce embedding dependence, inductive encoders that compose nodes from multimodal attributes as well as extension to heterogeneous graphs with type-aware tokenization and constraint-aware search. Besides that, it would be beneficial to try adapting our sequence scorer to node- and graph-level tasks instead of link-level only, or developing approaches for processing streaming updates with lightweight refresh of the counterfactual index to preserve the candidate-free, counterfactually trained core.

% End of main content

\vspace{-1em}
\section*{Acknowledgement}
\vspace{-1em}
This research is supported by the research funding from the Faculty of Information Technology, University of Science, Ho Chi Minh City, Vietnam. This research used the GPUs provided by the Intelligent Systems Lab at the Faculty of Information Technology, University of Science, VNU-HCM.

\vspace{-1em}
\bibliographystyle{apalike}
{\small
\bibliography{references}}

\end{document}